\pdfoutput=1

\documentclass[11pt]{article}

\usepackage[preprint]{acl}

\usepackage{times}
\usepackage{latexsym}

\usepackage[T1]{fontenc}

\usepackage[utf8]{inputenc}

\usepackage{microtype}

\usepackage{inconsolata}

\usepackage[acronym]{glossaries}
\glsdisablehyper
\usepackage{amsfonts,amsmath,amssymb}
\usepackage{graphicx}
\usepackage{pifont}
\usepackage{bbold}

\usepackage[dvipsnames]{xcolor}
\usepackage{xstring}
\usepackage[table-align-uncertainty, separate-uncertainty=true]{siunitx}
\usepackage{tabularx}
\usepackage{enumitem}
\usepackage{footnote}
\makesavenoteenv{tabular}
\makesavenoteenv{table}
\usepackage{tablefootnote}
\usepackage{adjustbox}
\usepackage{subcaption}

\usepackage{listings}
\usepackage[ruled]{algorithm2e}

\usepackage[noabbrev]{cleveref}

\DeclareMathOperator*{\argmax}{arg\,max}

\title{Self-Guided Unsupervised Contrastive Learning \\ for Extreme Zero-Shot Text Classification}

\author{
Quang Anh Nguyen$^{\ast \ddag}$,
Nadi Tomeh$^{\dag}$,
Mustapha Lebbah$^{\ast}$,
\\ \bf\large Thierry Charnois$^{\dag}$,
Hanene Azzag$^{\dag}$
\\
$^{\ast}${Université Paris-Saclay - DAVID Lab, UVSQ, Versailles, France} \\
$^{\dag}${Universit\'e Sorbonne Paris Nord - LIPN CNRS UMR 7030, Villetaneuse, France} \\
$^{\ddag}${Groupe BPCE - Paris, France}}

\newacronym{nlp}{NLP}{Natural Language Processing}
\newacronym{mltc}{MLTC}{multi-label text classification}
\newacronym{lwan}{LWAN}{Label-Wise Attention Networks}
\newacronym{pet}{PET}{Pattern-Exploiting Training}
\newacronym{llm}{LLM}{large language model}
\newacronym{icl}{ICL}{In-Context Learning}
\newacronym{fsl}{FSL}{few-shot learning}
\newacronym{zxmtc}{ZXMTC}{zero-shot extreme multi-label text classification}
\newacronym{xmtc}{XMTC}{extreme multi-label text classification}
\newacronym{clasp}{CLASP}{Curriculum Learning with Adversarial Self-training and Progressive Optimization}
\newacronym{st}{ST}{self-training}
\newacronym{ict}{ICT}{inverse cloze task}
\newacronym{lact}{LACT}{label-aware cloze task}
\newacronym{zsl}{ZSL}{zero-shot learning}
\newacronym{lm}{LM}{language model}

\begin{document}
\maketitle
\begin{abstract}
Extreme zero-shot multi-label text classification (ZXMTC) is the task of retrieving relevant labels from extremely large label spaces without any annotated document–label pairs. Prior work mainly relies on lexical matching or self-supervised contrastive learning, which can depend on shallow lexical signals or noisy pseudo-labels. We propose Curriculum Learning with Adversarial Self-training and Progressive Optimization (CLASP), a contrastive framework including Label-Aware Cloze Task (LACT) as an adversarial method to create pseudo-label-oriented pseudo pairs, encouraging learning richer semantic representations. CLASP progressively shifts from adversarial cloze-training to pseudo-label self-training. Experiments on large-scale ZXMTC benchmarks show that CLASP achieves the highest mean P@1, P@3, R@1, and R@3 among the methods evaluated on all four datasets.
\end{abstract}

\section{Introduction}

\Acrfull{xmtc} assigns relevant labels to a text from an extremely large label space (thousands or millions), introducing major challenges:  highly imbalanced label distributions and efficient training and inference.

Parabel \cite{yashoteja2018parabel}, Bonsai \cite{khandagale2019bonsaidiverseshallow}, XR-Linear \cite{hsiang2022xrlinear}, and AttentionXML \cite{you2019attentionxmllabeltreebasedattentionaware} use hierarchical label partitions to narrow the search space. Transformer-based methods include X-Transformer \cite{chang2020tamingpretrainedtransformersextreme}, LightXML, which samples negative labels dynamically \cite{jiang2021lightxmltransformerdynamicnegative}, and XR-Transformer, which recursively fine-tunes a transformer on objectives of increasing resolution \cite{zhang2021fastmultiresolutiontransformerfinetuning}. These methods were originally evaluated in supervised settings with annotated document--label pairs.

Recent research shift toward \acrfull{zxmtc} with no (instance, label) pairs available during training. The model has access only to raw documents and label descriptions. \Acrshort{zxmtc} is commonly formulated as semantic retrieval, where an encoder $\mathcal E$ maps both documents and labels into a shared embedding space for nearest-neighbor search.
\Acrshort{zxmtc} remains challenging, demands aligning label descriptions with long documents without supervision while handling millions of embeddings efficiently.
Existing approaches can be grouped as follows.

\textit{Lexical matching} such as TF-IDF or BM25 \cite{Robertson2009ThePR} rely on lexical overlap between documents and labels. They remain strong baselines with minimal computation.

\textit{Semantic baselines.} Pre-trained encoders (SentBERT \cite{reimers-gurevych-2019-sentence}, MPNet \cite{song2020mpnetmaskedpermutedpretraining}) provide semantically meaningful embeddings. However, general-purpose encoders need refinement to improve alignment.

\textit{Contrastive representation learning.}
Contrastive methods bring positive pairs closer in embedding space and distinguish them from negatives. Self-training uses model predictions to construct pseudo-labels and has been studied in vision and sequence generation \cite{zoph2020rethinkingpretrainingselftraining,9156610,He2020Revisiting}.
DeCLUTR \cite{giorgi-etal-2021-declutr} and RTS \cite{zhang-etal-2022-structural-contrastive} construct positive pairs from text spans or segments. The inverse cloze task (ICT) pairs a sampled sentence with its context \cite{lee-etal-2019-latent}, and MACLR adapts this idea to pair titles with document contents and adds positives through clustering \cite{xiong-etal-2022-extreme}.

We propose \acrshort{clasp}, an adversarial framework that constructs contrastive training pairs by removing informative segments associated with pseudo-label predictions. Across four benchmarks, CLASP improves on the base encoder and achieves the highest mean P@1, P@3, R@1, and R@3 among methods with results on all four datasets.

\section{Proposed method}
\newcommand{\simi}{{\mathrm{s}}}

\SetAlCapFnt{\fontsize{10pt}{12pt}\selectfont}
\SetAlCapNameFnt{\fontsize{10pt}{12pt}\selectfont}

\subsection{Problem formulation}
Let $X = \{x_i\}$ be a set of documents and $Y = \{ y_j\}$ be the set of labels, where each $y_j \in Y$ can be a textual description of each label.
In representation learning, we aim to train an encoder $\mathcal E$ that maps texts, documents $x_i$ or labels $y_i$, into the same latent space, so that semantically similar inputs yield similar embeddings. Predictions are made with nearest-neighborhood search in this latent space:
\begin{align}
    \simi_{\mathcal E} (x_i, y_j) = \exp{\left(\mathcal E (x_i) \cdot \mathcal E(y_j)/\tau\right)}
\end{align}

\subsection{\Acrshort{clasp} algorithm}

\subsubsection{Pre-training with \acrshort{ict}}
\label{sub:ict}
In the original \acrfull{ict}, a randomly sampled sentence serves as a pseudo-query and its surrounding text as the positive context \cite{lee-etal-2019-latent}. We use title--content pairs, following the adaptation used in MACLR \cite{xiong-etal-2022-extreme}. Writing $s_{i1}$ for document $i$'s title and $s_{i2},\ldots,s_{im}$ for its content, let $\bar x_i=(s_{i2},\ldots,s_{im})$ and $\bar y_i=s_{i1}$. The \acrshort{ict} objective is:
\begin{equation}
    \label{eq:ict loss}
     \mathcal L_{\rm ICT} = \sum_{i=1}^N - \log \frac{\simi_{\mathcal E} \left(\bar x_i, \bar y_i)\right)}{\sum_{j=1}^N \simi_{\mathcal E} \left(\bar x_i, \bar y_j)\right)}
\end{equation}

\subsubsection{\Acrfull{lact}}
\label{sub:lact}

Generally, \acrfull{st} implies training the model with pseudo positive pairs generated by itself. For pseudo positive pairs $\{ (x_i, \hat y_i) \}$:
\begin{equation}
    \label{eq:selftrain loss}
    \mathcal L_{\rm ST} = \sum_{i=1}^N \frac{
        \sum_{j=1}^N - \delta_{ij}\log \frac{\simi_{\mathcal E} \left(x_i, \hat y_j  \right)} {\sum_{j^\prime=1}^N \simi_{\mathcal E} \left(x_i, \hat y_{j^\prime} \right)}
    }{
        \sum_{j=1}^N \delta_{ij}
    }
\end{equation}
Where $\delta_{ij} = \mathbb 1_{\hat y_i = \hat y_j}$ indicates instances with same pseudo labels.

\begin{algorithm}[t]
\caption{\Acrfull{clasp}}
\label{algo:curriculum selftrain}
\small
\SetKwFunction{ComputeLoss}{ComputeLoss}
\SetKw{And}{and}
\SetKw{Or}{or}
\KwIn{Encoder $\mathcal E$, documents $X$, parameters $T, T_1, T_2$, scoring function $g$}
\KwOut {Trained encoder $\mathcal E$}
        Use $\mathcal E$ to retrieve $\hat y$ for all $x \in X$\;
    \For{$t \leftarrow 1$ \KwTo $T$}{
        Sample a batch $\{x_i\} \subset X$\;
        \uIf(\tcp*[f]{ICT}){$t \le T_1$}{
            $\mathcal L \leftarrow \mathcal L_{\rm ICT}(\bar x_i, \bar y_i)$\;
        }\uElseIf(\tcp*[f]{LACT+selftrain}){$t\le T_1+T_2$}{
            $\alpha_t \rightarrow \frac{T_1+T_2-t}{T_2}$ \;
            Stochastic approximation $\mathcal L \leftarrow (1-\alpha_t)\mathcal L_{\rm ST}(\tilde x_i, \hat y_i) + \alpha_t \mathcal L_{\rm LACT} (\tilde x_i, s_{ik_i})$\;
        }\Else(\tcp*[f]{selftrain}){
            $\mathcal L \leftarrow \mathcal L_{\rm ST}(x_i, \hat y_i)$\;
        }
        $\mathcal L \leftarrow \mathcal L + \mathcal L_{\rm reg}$\;
        Train $\mathcal E$ by minimizing $\mathcal L$\;
    }
\end{algorithm}

RTS samples document segments \cite{zhang-etal-2022-structural-contrastive}, and title-based ICT uses the document title \cite{xiong-etal-2022-extreme}. Our \textbf{\Acrfull{lact}} instead uses a predicted label to identify and remove an informative sentence.
Observing that naive self-training adds no new information and instead may amplify noise, we deliberately corrupt the $(x_i, \hat y_i)$ pair to create a more challenging training.
Given a document $x_i = (s_{i1}, s_{i2}, ..., s_{im})$, for which $\hat y_i$ is a predicted pseudo label. The most similar sentence to $\hat y_i$, called \emph{key sentence}, is identified based on a scorer $g$:
\begin{equation}
    k_i = \argmax_j g(s_{ij}, \hat y_i)
\end{equation}

Naturally, $g$ could be based on $\mathcal E$, e.g. $g = s_{\mathcal E}$. However, extensively embedding all sentences of every $x$ during training is costly, especially with long documents.
Introducing an independent model here may induce additional useful information. Therefor, among strong light-weight encoders, we utilize TF-IDF, trained on the learning corpus.

To prevent trivial learning (as $s_{ik_i}$ is literally in $x_i$), we remove $s_{ik_i}$ from $x$ to create the corrupted input $\tilde x_i = x_i \backslash \{s_{ik_i}\}$. The \acrshort{lact} loss is adapted from \cref{eq:selftrain loss}, replacing $(x_i, \hat y_i)$ with $(\tilde x_i, s_{ik_i})$:
\begin{equation}
    \label{eq:lact loss}
    \mathcal L_{\rm LACT} = \sum_{i=1}^N \frac{
        \sum_{j=1}^N - \delta_{ij}\log \frac{\simi_{\mathcal E} \left(\tilde x_i, s_{jk_j}\right)}{\sum_{j^\prime=1}^N \simi_{\mathcal E} \left(\tilde x_i, s_{j^\prime k_j} \right)}
    }{
        \sum_{j=1}^N \delta_{ij}
    }
\end{equation}

\begin{table*}[t]

\adjustbox{max width=\textwidth}{
\begin{tabular}{l|ccccccc|ccccccc}
    \hline
    Method & P@1 & P@3 & P@5 & R@1 & R@3 & R@5 & R@10 & P@1 & P@3 & P@5 & R@1 & R@3 & R@5 & R@10 \\
    \hline
    & \multicolumn{7}{c|}{\textbf{LF-Amazon-131K}} & \multicolumn{7}{c}{\textbf{LF-WikiSeeAlso-320K}} \\
    \hline
TF-IDF & 12.38 & 11.50 & 9.14 & 6.91 & 18.14 & 23.21 & 29.32 & 10.71 & 8.90 & 7.15 & 5.92 & 13.03 & 16.48 & 21.60 \\
BM25 & 17.4 & 11.8 & 8.8 & 10.0 & 18.5 & 22.4 & 26.8 & 18.5 & 12.0 & 9.0 & 10.1 & 17.5 & 21.0 & 25.4 \\
GloVe & 3.67 & 2.78 & 2.15 & 2.05 & 4.33 & 5.44 & 7.23 & 3.86 & 2.76 & 2.21 & 2.12 & 4.11 & 5.22 & 6.95 \\
SentBERT & 1.86 & 1.44 & 1.14 & 1.01 & 2.22 & 2.88 & 4.01 & 1.71 & 1.27 & 1.06 & 1.08 & 2.16 & 2.90 & 4.17 \\
SimCSE & 10.13 & 8.61 & 6.69 & 5.61 & 13.39 & 16.84 & 21.27 & 9.03 & 6.64 & 5.22 & 4.99 & 9.89 & 12.34 & 15.93 \\
MPNet & 13.94 & 11.41 & 8.82 & 7.82 & 18.08 & 22.58 & 27.91 & 13.75 & 11.93 & 9.58 & 8.14 & 17.77 & 22.21 & 28.11 \\
ICT & 13.82 & 11.41 & 8.90 & 7.76 & 18.09 & 22.80 & 28.94 & 10.76 & 10.05 & 8.12 & 6.12 & 14.32 & 18.05 & 23.01 \\
XR-Linear & 7.56 & 7.84 & 7.30 & 4.05 & 12.11 & 18.32 & 29.17 & 4.73 & 4.27 & 3.90 & 2.23 & 5.83 & 8.64 & 14.18 \\
TAS-B & 13.5 & 12.3 & 9.6 & 8.1 & 20.3 & 25.5 & 31.3 & 23.7 & \underline{16.1} & \textbf{12.5} & 13.1 & \underline{23.8} & \textbf{29.2} & \textbf{36.5} \\
MACLR & 18.13 & \underline{15.42} & \underline{11.93} & 10.35 & 24.45 & 30.43 & \underline{37.28} & 16.31 & 13.53 & 10.78 & 9.71 & 20.39 & 25.37 & 32.05 \\
RTS & 18.74 & 15.30 & \textbf{11.96} & 10.64 & 24.16 & \underline{30.45} & \underline{38.19} & 18.64 & 15.14 & \underline{12.07} & 10.86 & 22.68 & \underline{28.29} & 35.47 \\
GPT-3.5 (free) & 17.1 & 11.0 & 8.4 & 9.7 & 17.7 & 21.9 & 27.4 & \underline{24.6} & 15.6 & 11.6 & \underline{13.3} & 22.8 & 27.1 & 32.7 \\
ICXML-content & \underline{22.5} & 14.8 & 10.9 & \textbf{14.1} & \underline{26.6} & \underline{32.0} & 34.9 & 24.1 & 15.0 & 10.9 & 12.8 & 20.1 & 24.2 & 30.1 \\
ICXML-label & \textbf{23.4} & \textbf{16.0} & \underline{11.9} & \underline{13.4} & \underline{25.0} & 30.0 & 35.7 & \textbf{27.8} & \textbf{16.9} & \textbf{12.5} & \underline{14.9} & \textbf{24.6} & \underline{29.0} & \underline{35.6} \\
ICXML-retrieval & \underline{22.0} & \underline{15.5} & 11.5 & \underline{13.5} & \textbf{27.9} & \textbf{34.2} & \textbf{40.4} & \underline{25.2} & 14.1 & 10.5 & \textbf{15.2} & 22.5 & 25.6 & \underline{36.1} \\
CLASP & 21.00 & 14.26 & 10.66 & 11.94 & 22.47 & 27.18 & 33.42 & 23.89 & \underline{15.68} & \underline{11.98} & 13.15 & \underline{22.93} & 27.73 & 34.19 \\
\hline
& \multicolumn{7}{c|}{\textbf{LF-Wikipedia-500K}} & \multicolumn{7}{c}{\textbf{LF-Amazon-1M}} \\*
\hline
TF-IDF & 20.30 & 12.98 & 9.96 & 7.25 & 12.91 & 15.98 & 20.31 & 7.68 & 9.20 & 7.23 & 5.61 & 19.30 & 24.92 & 31.76 \\
GloVe & 2.19 & 1.52 & 1.23 & 0.85 & 1.66 & 2.18 & 3.10 & 4.05 & 4.07 & 3.07 & 2.91 & 8.42 & 10.44 & 12.90 \\
SentBERT & 0.17 & 0.15 & 0.13 & 0.05 & 0.13 & 0.18 & 0.30 & 2.82 & 2.87 & 2.13 & 2.03 & 5.91 & 7.21 & 8.80 \\
SimCSE & 14.32 & 6.84 & 4.55 & 4.24 & 8.03 & 11.26 & 14.35 & 3.33 & 3.69 & 2.74 & 2.38 & 7.66 & 9.38 & 11.43 \\
MPNet & 22.46 & 12.87 & 9.49 & 8.74 & 14.07 & 16.76 & 20.64 & 8.29 & 8.87 & 6.80 & 6.04 & 18.64 & 23.51 & 29.35 \\
ICT & 17.74 & 9.67 & 7.06 & 7.35 & 11.60 & 13.84 & 17.19 & 8.66 & 9.26 & 7.13 & 6.30 & 19.45 & 24.60 & 30.73 \\
XR-Linear & 10.67 & 8.77 & 7.61 & 3.69 & 8.58 & 12.11 & 19.80 & 5.19 & 5.48 & 5.26 & 3.63 & 11.30 & 17.94 & 31.18 \\
MACLR & \underline{28.44} & \underline{17.75} & \underline{13.53} & \underline{10.40} & \underline{18.16} & \underline{22.38} & \underline{28.52} & \underline{9.58} & \underline{10.41} & \underline{8.03} & \underline{7.38} & \underline{22.01} & \underline{27.72} & \underline{34.48} \\
RTS & \underline{30.67} & \underline{19.03} & \underline{14.34} & \underline{10.58} & \underline{18.48} & \underline{22.51} & \underline{28.23} & \underline{10.00} & \textbf{10.95} & \textbf{8.41} & \underline{7.34} & \textbf{23.09} & \textbf{29.14} & \textbf{36.30} \\
CLASP & \textbf{37.13} & \textbf{21.37} & \textbf{15.65} & \textbf{12.95} & \textbf{21.02} & \textbf{24.96} & \textbf{30.38} & \textbf{17.36} & \underline{10.78} & \underline{7.88} & \textbf{12.64} & \underline{22.53} & \underline{27.18} & \underline{33.24} \\
\hline
\end{tabular}
}
\caption[\Acrshort{zxmtc} evaluation.]{\Acrshort{zxmtc} evaluation on four datasets. Bold denotes the best value and underlining denotes the next two distinct values.}
\label{tab:zxmtc-1}
\end{table*}

\subsubsection{Progressive multi-task: LACT and ST}

Training starts with a label-oriented cloze task with $\mathcal L_{\rm LACT}(\tilde x_i, s_{ik_i})$ and then gradually shifts to self-training with $\mathcal L_{\rm ST}(\tilde x_i, \hat y_i)$. Our training loss combines both \acrshort{lact} and \acrshort{st}, with a linear scheduler $\alpha$ from $1$ to $0$:
\begin{equation}
    \label{eq:loss mixed}
    \mathcal L = (1-\alpha)\mathcal L_{\rm ST}(\tilde x_i, \hat y_i) + \alpha\mathcal L_{\rm LACT}(\tilde x_i, s_{ik_i})
\end{equation}

Training with $\mathcal L_{\rm LACT}(\tilde x_i, s_{ik_i})$ fallbacks to matching two segments of a document. As $\hat y_i$ is not evolved, the error when predicting $\hat y_i$ will not propagate in future training.
Training with $\mathcal L_{\rm ST}(\tilde x_i, \hat y_i)$ provides additional signals than $\mathcal L_{\rm ST}(x_i, \hat y_i)$. As $g$ (TF-IDF) is lexical matching, this encourages exploiting additional semantic signals than relying on trivial lexical cues.

In \cref{eq:loss mixed}, encoding $\tilde x_i, \hat y_i, \tilde x_i \text{ and } s_{ik_i}$ increases computational cost, we adopt a stochastic approximation strategy instead. For each $x$, $\mathcal L \leftarrow \mathcal L_{\rm ST}(\tilde x_i, \hat y_i)$ with probability $1-\alpha_t$ and $\mathcal L \leftarrow \mathcal L_{\rm LACT}(\tilde x_i, s_{ik_i})$ with probability $\alpha_t$.
Beyond reducing computation, this naturally integrates with the proposed curriculum strategy, where $\alpha_t$ progressively control the transition.

\subsubsection{Regularization}

\cite{gao-etal-2021-simcse} confirms that dropout acts as a data augmentation. If the same instance $x_i$ goes through $\mathcal E$ twice, the two slightly different embeddings $\mathcal E(x_i)$ and $\mathcal E(x_i^+)$ should have similar semantics. Also, randomly sampled labels $\{y_j^{\rm reg}\}$ from $Y$ are considered negative labels. Thus, a regularization term is added:
\begin{equation}
    \label{eq:reg loss}
    \mathcal L_{\rm reg} = \sum_{i=1}^N - \log \frac{
        \simi_{\mathcal E} \left(x_i, x_i^+ \right)
        }{
            \simi_{\mathcal E} \left(x_i, x_i^+\right) + \sum_j \simi _{\mathcal E} \left(x_i, y^{\rm reg}_j\right)
        }
\end{equation}

Minimizing $\mathcal L_{\rm reg}$ enforces that embedding displacement by dropout is minimal compared to the distance to random labels.

\subsubsection{Summary of the \acrshort{clasp} algorithm}

We use \texttt{all-MiniLM-L12-v2} \footnote{Model card: \url{https://huggingface.co/sentence-transformers/all-MiniLM-L12-v2}.}, a MiniLM-based sentence encoder \cite{wang2020minilm} fine-tuned with a contrastive sentence-pair objective. We chose it for its compact size (see \cref{app:benchmark-st}).

The training procedure is summarized in \Cref{algo:curriculum selftrain}, consisting of three stages: \acrshort{ict}, progressive mixing \acrshort{lact} and \acrshort{st}, and \acrshort{st} (implementation details in \cref{app:details}).

\section{Experiments}

\subsection{Data, baselines and evaluation}

We evaluate on four public \acrshort{zxmtc} datasets \cite{Bhatia16,10.1145/3447548.3467426} derived from Amazon recommendation and Wikipedia articles, with label sets ranging from 131K to 1M in size. Details are presented in \cref{tab:zxmtc:data}.

We take the four-dataset baselines from Table 4 of \citet{zhang-etal-2022-structural-contrastive}. For BM25, TAS-B, GPT-3.5 free generation, and the three ICXML variants, we take results from Table 2 of \citet{zhu-zamani-2024-icxml}, which reports results on two datasets. We convert proportions from that table to percentages.
More details on these approches can be found in \cref{app:baseline}.
Where possible, the methods trained on unsupervised data and the label set are then evaluated on the same test set. We evaluate with information retrieval metrics over the top-$k$ labels retrieved by embedding similarity: Precision@k (P@$k$) and Recall@k (R@$k$)
(see \cref{app:zxmtc-metrics}).

\subsection{Main results}

\Cref{tab:zxmtc-1} gives results by dataset. \Cref{tab:zero-4} gives the unweighted mean of the displayed scores for methods evaluated on all four datasets.

TF-IDF outperforms several encoder baselines, including Sentence-BERT and SimCSE, on all four datasets. MACLR and RTS generally outperform the simpler lexical and encoder baselines.

CLASP achieves the highest mean P@1, P@3, R@1, and R@3 among the methods evaluated on all four datasets. It leads on all seven reported metrics on LF-Wikipedia-500K and on P@1 and R@1 on LF-Amazon-1M. RTS leads on mean P@5, R@5, and R@10.

On LF-Amazon-131K and LF-WikiSeeAlso-320K, the stronger ICXML variants lead CLASP on several metrics. CLASP exceeds GPT-3.5 free generation on all seven metrics on LF-Amazon-131K and on five of seven on LF-WikiSeeAlso-320K. Zhu and Zamani report no results on the two larger datasets, so the four-dataset mean excludes these methods \cite{zhu-zamani-2024-icxml}.

\begin{table}
\adjustbox{max width=\columnwidth}{
\begin{tabular}{l|ccccccc}
        \hline
        Method & P@1 & P@3 & P@5 & R@1 & R@3 & R@5 & R@10 \\
        \hline
TF-IDF & 12.77 & 10.65 & 8.37 & 6.42 & 15.85 & 20.15 & 25.75 \\
GloVe & 3.44 & 2.78 & 2.17 & 1.98 & 4.63 & 5.82 & 7.55 \\
SentBERT & 1.64 & 1.43 & 1.12 & 1.04 & 2.61 & 3.29 & 4.32 \\
SimCSE & 9.20 & 6.45 & 4.80 & 4.31 & 9.74 & 12.46 & 15.75 \\
MPNet & 14.61 & 11.27 & 8.67 & 7.69 & 17.14 & 21.27 & 26.50 \\
ICT & 12.75 & 10.10 & 7.80 & 6.88 & 15.87 & 19.82 & 24.97 \\
XR-Linear & 7.04 & 6.59 & 6.02 & 3.40 & 9.46 & 14.25 & 23.58 \\
MACLR & \underline{18.12} & \underline{14.28} & \underline{11.07} & \underline{9.46} & \underline{21.25} & \underline{26.48} & \underline{33.08} \\
RTS & \underline{19.51} & \underline{15.11} & \textbf{11.70} & \underline{9.86} & \underline{22.10} & \textbf{27.60} & \textbf{34.55} \\
CLASP & \textbf{24.85} & \textbf{15.52} & \underline{11.54} & \textbf{12.67} & \textbf{22.24} & \underline{26.76} & \underline{32.81} \\
        \hline
\end{tabular}
}
\caption[\Acrshort{zxmtc} evaluation]{\Acrshort{zxmtc} evaluation averaged across datasets. Bold denotes the best value and underlining denotes the next two distinct values.}
\label{tab:zero-4}
\end{table}

\subsection{Ablation Studies}
\label{subsec:zxmtc-ablation}

\begin{table}[t]
\adjustbox{max width=\columnwidth}{
\begin{tabular}{l|ccccccc}
\hline
        Base model                      & P@1       & P@3       & P@5       & R@1       & R@3       & R@5       & R@10         \\
\hline
\multicolumn{8}{c}{\textbf{LF-Amazon-131K}} \\
\hline
        Self-training       &-0.73 &-0.10 &-0.04 &-0.51 &-0.24 &-0.98 &+0.26 \\
        CLASP+                  &\bf+1.39 &\bf+1.28 &\bf+0.95 &\bf+0.76 &\bf+1.9 &\bf+1.49 &\bf+2.82 \\
        CLASP                 &+0.55 &+0.59 &+0.45 &+0.29 &+0.89 &+0.29 &+1.76 \\
        CLASP w/o ICT               &-0.01 &-0.05 &-0.05 &-0.06 &-0.10 &-0.99 &+0.13 \\
        CLASP w/o LACT              &+0.34 &+0.38 &+0.35 &+0.14 &+0.57 &+0.06 &+1.28 \\
\hline
\multicolumn{8}{c}{\textbf{LF-WikiSeeAlso-320K}} \\
\hline
        Self-training       &-0.04 &+0.07 &+0.06 &-0.05 &+0.06 &+0.10 &+0.19  \\
        CLASP+                  &-6.31 &-3.94 &-3.02 &-3.79 &-6.58 &-7.98 &-10.02 \\
        CLASP                 &+0.46 &+0.34 &+0.22 &+0.34 &+0.52 &+0.58 &+0.61  \\
        CLASP w/o ICT               &\bf+0.50 &\bf+0.42 &\bf+0.29 &\bf+0.35 &\bf+0.65 &\bf+0.72 &\bf+0.81 \\
        CLASP w/o LACT              &+0.45 &+0.31 &+0.21 &+0.30 &+0.47 &+0.53 &+0.60  \\
\hline
\multicolumn{8}{c}{\textbf{LF-Wikipedia-500K}} \\
\hline
        Self-training       &+5.20 &+2.52 &+1.70 &+1.58 &+2.09 &+2.27 &+2.40  \\
        CLASP+                  &-12.29 &-8.28 &-6.41 &-3.31 &-6.43 &-8.07 &-10.46  \\
        CLASP                 &+6.86 &+3.32 &+2.25 &+2.17 &+2.86 &+3.12 &+3.33  \\
        CLASP w/o ICT               &\bf+7.08 &\bf+3.50 &\bf+2.39 &\bf+2.19 &\bf+3.01 &\bf+3.31 &\bf+3.61 \\
        CLASP w/o LACT              &+6.83 &+3.33 &+2.27 &+2.12 &+2.82 &+3.12 &+3.37 \\
\hline
\multicolumn{8}{c}{\textbf{LF-Amazon-1M}} \\
\hline
        Self-training       &-0.29 &-0.15 &-0.07 &-0.22 &-0.31 &-0.25 &-0.08 \\
        CLASP+                  &\bf+0.67 &\bf+0.42 &\bf+0.33 &\bf+0.49 &\bf+0.88 &\bf+1.16 &\bf+1.45 \\
        CLASP                 &+0.23 &+0.18 &+0.16 &+0.17 &+0.40 &+0.57 &+0.84  \\
        CLASP w/o ICT               &+0.52 &+0.35 &+0.27 &+0.39 &+0.75 &+0.98 &+1.27 \\
        CLASP w/o LACT              &+0.23 &+0.16 &+0.14 &+0.18 &+0.35 &+0.51 &+0.74 \\

\hline
\end{tabular}
}
\caption[Improvements over base \acrshort{st} models and ablation studies.]{Improvements over base \acrshort{st} models and ablation studies. CLASP+ is the variant where the pseudo labels $\hat y_i$ is retrieved after each stage.}
\label{tab:zxmtc-2}
\end{table}

\Cref{tab:zxmtc-2} shows results obtained with different configurations of our algorithm CLASP, including the variant CLASP+ where the pseudo labels $\hat y_i$ is retrieved after each stage\footnote{at step $t=T_1$ and step $t=T_1+T_2$}. The scores are algebraic gain compared to the performance of the base model All-MiniLM-L12-v2 (\cref{app:benchmark-st}).

Vanilla contrastive self-training does not improve over the base model (except on LF-Wikipedia-500K), while CLASP does. As they both use pseudo labels predicted $\mathcal E$ before training, this indicates effectiveness of CLASP in controlling pseudo label noise.

Meanwhile, the effects of ICT and LACT depend on dataset type. For Amazon datasets, the overall best variant is CLASP+. However, for Wikipedia datasets, the best variant is CLASP with ICT removed. Further explaination in \cref{app:ablation} conclude that ICT (and their for the used of pseudo labels of the model after ICT in CLASP+) in fact encourages relying on lexical overlap and thus harm classification performance on Wikipedia data.

\section{Conclusion}

In this work we addressed \acrshort{zxmtc}, characterized by the absence of labeled data and an extremely large label space.
We proposed a curriculum for contrastive self-training that uses \acrlong{lact} to construct harder positive pairs. CLASP improves on standard self-training in the reported ablations and achieves the highest mean P@1, P@3, R@1, and R@3 among the methods evaluated on all four datasets.

\section{Limitations}

First, like most \acrshort{zxmtc} approaches, it strongly depends on meaningful label descriptions. Second, the method assumes a static label space and does not explicitly address dynamic or evolving labels. Finally, part of the observed performance gains comes from the underlying pre-trained encoder. Nevertheless, the proposed curriculum-guided contrastive framework improves results beyond the base model alone, showing that it provides complementary benefits.

\section*{Acknowledgments}
This work was granted access to the HPC resources of IDRIS under the allocation
2026-AD011015761 made by GENCI on the supercomputer Jean Zay.

\bibliography{references}

\appendix

\section{Evaluation Metrics for Information Retrieval}
\label{app:zxmtc-metrics}

Let $x_i$ be an instance of a dataset of $n$ instances. Let $Y_i \subset Y$ be the set of relevant labels, and $\hat Y_i^k$ be the top-$k$ labels based on similarity to the input query in the embedding space $\mathcal E$:
\begin{align}
    \hat Y_i^k = \underset{y \in Y}{\mathrm{top} \- k} \left[\mathcal E (x_i) \cdot \mathcal E(y) \right]
\end{align}

P@$k$ and R@$k$ are calculated for each instance and averaged uniformly over all instances:
\begin{align}
    \mathrm{P} @k &= \frac{1}{n} \sum_{i=1}^n \frac{\left\vert \hat Y_i^k \cap Y_i \right\vert}{\left\vert \hat Y_i^k \right\vert}  \\
    \mathrm{R} @k &= \frac{1}{n} \sum_{i=1}^n \frac{\left\vert \hat Y_i^k \cap Y_i \right\vert}{\left\vert Y_i \right\vert}
\end{align}

\section{Details of baselines}
\label{app:baseline}
\begin{itemize}
    \item Lexical matching approaches:
    \begin{itemize}
        \item \textbf{TF-IDF} \cite{rajaraman2012mining} which represents instances and labels by sparse TF-IDF features and retrieve top labels based on similarity of these features.
        \item \textbf{BM25} \cite{DBLP:conf/trec/RobertsonWJHG94} is a term-based ranking model that scores documents based on their term frequencies and document lengths.
        \item \textbf{GloVe} \cite{pennington-etal-2014-glove} uses dense average word embeddings trained on co-occurrence statistics to measure similarity between instances and labels.
    \end{itemize}
    \item Contrastive representation learning:
    \begin{itemize}
    \item \textbf{SentBERT} \cite{devlin2019bert,reimers-gurevych-2019-sentence}: a sentence encoder trained as siamese networks on semantic textual similarity task to derive semantically meaningful embeddings.
    \item \textbf{SimCSE} \cite{gao-etal-2021-simcse} is an unsupervised contrastive learning method that constructs positive pairs by dropout as data augmentation, and fine-tunes a BERT siamese architecture.
    \item \textbf{MPNet} \cite{song2020mpnetmaskedpermutedpretraining} uses masked and permuted language modeling for pretraining. The separately fine-tuned sentence encoder \texttt{all-mpnet-base-v2} \footnote{Model card: \url{https://huggingface.co/sentence-transformers/all-mpnet-base-v2}.} is evaluated in our sentence encoder benchmark.
    \item \textbf{ICT} \cite{lee-etal-2019-latent} trains a dual encoder to rank each sampled sentence' s matching context above other contexts. The reported baseline uses the title-prediction variant described by \citet{zhang-etal-2022-structural-contrastive}.
    \item \textbf{TAS-B} \cite{hofstätter2021efficientlyteachingeffectivedense} trains a lightweight bi-encoder using supervision from a cross-encoder model and ColBERT on the MS MARCO dataset.
    \item \textbf{MACLR}  \cite{xiong-etal-2022-extreme} utilizes a two-stage pre-training procedure. It leverages the ICT task to construct (context, title) pairs and employs unsupervised K-means clustering to generate additional positive pairs for contrastive learning.
    \item \textbf{RTS} \cite{zhang-etal-2022-structural-contrastive} splits documents into random, contiguous, non-overlapping segments and constructs positive pairs from segments of the same document. It also uses title--segment pairs for the Amazon datasets.
    \end{itemize}
    \item LLM-based inference
    \begin{itemize}
    \item \textbf{GPT-3.5 free generation} prompts the model with the test instance and task instructions, then maps the generated strings to labels using semantic matching \cite{zhu-zamani-2024-icxml}.
    \item \textbf{ICXML} builds in-context demonstrations, generates and maps candidate labels, then reranks them with an LLM. The content, label, and retrieval variants differ in how they construct demonstrations \cite{zhu-zamani-2024-icxml}.
    \end{itemize}
\end{itemize}

\section{ZXMTC datasets}

Table \cref{tab:zxmtc:data} summarizes statistics of four studied datasets for \acrshort{zxmtc}.

\begin{table}[h]
    \centering
    \adjustbox{max width=\columnwidth}{
    \begin{tabular}{l|ccc}
        \hline
        Dataset&
        $N_{\rm train}$&
        $N_{\rm test}$&
        $N_{\rm label}$
        \\
        \hline
        LF-Amazon-131K&
        294,805&
        134,835&
        131,073
        \\
        LF-WikiSeeAlso-320K&
        693,082&
        177,515&
        312,330
        \\
        LF-Wikipedia-500K&
        1,813,391&
        783,743&
        501,070
        \\
        LF-Amazon-1M&
        914,179&
        1,465,767&
        960,106
        \\
        \hline
    \end{tabular}
    }
    \caption[\Acrshort{zxmtc} datasets]{\Acrshort{zxmtc} datasets: number of training ($N_{\rm train}$) and test documents ($N_{\rm test}$), number of labels ($N_{\rm label}$).}
    \label{tab:zxmtc:data}
\end{table}

\section{Base models statistics of baselines}

\Cref{tab:zxmtc-size} summarizes the number of parameters and the embedding dimension of base models used in diffent baselines.

\begin{table}[h]
    \centering
    \adjustbox{max width=\columnwidth}{
    \begin{tabular}{l|lccc}
        \hline
        Method      & Base model        & Parameters      & Dimension       & Sequence length \\ \hline
        SentBERT & BERT-base & 110M & 768 & 512 \\
        SimCSE & BERT-base & 110M & 768 & 512 \\
        MPNet & MPNet-base & 0.1B & 768 & 512 \\
        ICT & BERT-base & 110M & 768 & 512 \\
        TAS-B & BERT-base & 110M & 768 & 512 \\
        MACLR & BERT-base & 110M & 768 & 512 \\
        RTS & MPNet-base & 0.1B & 768 & 512 \\
        Ours & All-miniLM-L12 & 33.4M & 384 & 256 \\
        \hline
    \end{tabular}
    }
    \caption{Base model statistics of \acrshort{zxmtc} methods.}
    \label{tab:zxmtc-size}
\end{table}

\section{Implementation Details}
\label{app:details}

All experiments are implemented using the HuggingFace Transformers library and PyTorch. The backbone encoder is All-MiniLM-L12-v2 (\cref{app:benchmark-st}).

During training, embeddings are optimized using the AdamW optimizer. The initial learning rate is set to $1\times10^{-5}$ during pre-training, followed by linear decay.

In training, theoretically as large as possible for in-batch contrastive learning. Here training is performed on a H200 GPU with a batch size $N$ of 128 due to memory limitation. The initial \acrshort{ict} pre-training stage is conducted for $T_1=25000$ steps. Curriculum-guided mixed \acrshort{lact}+\acrshort{st} stages last for $T_2=50000$ steps and finally $25000$ steps of self-training.

\section{Benchmarking pre-trained semantic sentence transformers}
\label{app:benchmark-st}

In our preliminary experiments, we benchmark following sentence transformers. These are general purpose models that has been pre-trained for semantic similarity on a concatenated dataset of over 1 billion sentence pairs\footnote{For more details, model cards are available at \url{https://www.sbert.net/docs/sentence_transformer/pretrained_models.html}}:
All-MPNet-base-v2,
All-MiniLM-L12-v2,
All-MiniLM-L6-v1,
All-DistilRoBERTa-v1. See \cref{tab:zero-1} for complete results on four datasets.

\begin{table*}[t]
\adjustbox{max width=\textwidth}{
\begin{tabular}{l|cccccccc}
\hline
        Base model                      & P@1       & P@3       & P@5       & R@1       & R@3       & R@5       & R@10  & R@100         \\
\hline
\multicolumn{9}{c}{\textbf{LF-Amazon-131K}} \\
\hline
        All-MPNet-base-v2               &19.48      &12.77      &9.63       &11.23      &20.36      &24.83      &30.65      &\bf48.57   \\
        All-MiniLM-L12-v2               &\bf20.45   &\bf13.67   &\bf10.21   &\bf11.65   &\bf21.58   &\bf26.89   &\bf31.66   &47.78      \\
        All-MiniLM-L6-v2                &18.56      &12.44      &9.37       &10.59      &19.73      &24.03      &29.62      &34.70      \\
        All-DistilRoBERTa-v1            &18.80      &12.39      &9.37       &10.69      &19.71      &24.05      &29.44      &45.35      \\
\hline
\multicolumn{9}{c}{\textbf{LF-WikiSeeAlso-320K}} \\
\hline
        All-MPNet-base-v2               &\bf23.96   &\bf15.72   &\bf12.10   &\bf13.20   &\bf23.16   &\bf28.16   &\bf34.95   &\bf56.76   \\
        All-MiniLM-L12-v2               &23.43      &15.34      &11.76      &12.81      &22.41      &27.15      &33.58      &53.96      \\
        All-MiniLM-L6-v2                &21.92      &14.50      &11.15      &11.90      &21.14      &25.74      &32.09      &52.95      \\
        All-DistilRoBERTa-v1            &19.55      &13.08      &10.15      &10.42      &18.79      &23.15      &29.28      &50.74      \\
\hline
\multicolumn{9}{c}{\textbf{LF-Wikipedia-500K}} \\
\hline
        All-MPNet-base-v2               &27.13      &16.74      &12.58      &9.50       &16.62      &20.21      &25.39      &44.70      \\
        All-MiniLM-L12-v2               &\bf30.27   &\bf18.05   &\bf13.40   &\bf10.78   &\bf18.16   &\bf21.84   &\bf27.05   &\bf45.41   \\
        All-MiniLM-L6-v2                &24.96      &15.24      &11.48      &8.95       &15.47      &18.87      &23.82      &42.30      \\
        All-DistilRoBERTa-v1            &10.87      &7.06       &5.51       &4.05       &7.46       &9.44       &12.61      &27.86      \\
\hline
\multicolumn{9}{c}{\textbf{LF-Amazon-1M}} \\
\hline
        All-MPNet-base-v2               &15.63      &9.66       &7.07       &11.35      &20.17      &24.38      &29.95      &47.56      \\
        All-MiniLM-L12-v2               &\bf17.13   &\bf10.60   &\bf7.72    &\bf12.47   &\bf22.13   &\bf26.61   &\bf32.40   &\bf49.99   \\
        All-MiniLM-L6-v2                &16.50      &10.22      &7.47       &12.01      &21.34      &25.73      &31.42      &48.93      \\
        All-DistilRoBERTa-v1            &16.13      &9.91       &7.22       &11.71      &20.66      &24.86      &30.27      &46.77      \\
\hline
\end{tabular}
}
\caption{Evaluation in \acrshort{zsl} of base sentence transformers for \acrshort{zxmtc}.}
\label{tab:zero-1}
\end{table*}

\Cref{tab:zero-1} shows the performance of different pre-trained sentence transformers, without any further training on any individual dataset. Notice that despite having smaller size (\cref{tab:zxmtc-size}), compared to MPNet and DistilRoBERTa architectures, the MiniLM family offers strong performance, without any learning methods. We choose All-MiniLM-L12-v2 for following experiments as the base model for our training procedure due to its smaller size.

On the other hand, when compared with other baselines in the following section, the sentence transformers in study also show great performance. We attribute this achievement to their pre-training, where they learn to produce semantically rich embeddings. The pre-training effectiveness is a result of the large mix dataset constructed from various sources: Q\&A (Quora, PAQ, Stack Exchange, MS MARCO), research citations (S2ORC), NLI (SNLI, MultiNLI), paraphrasing (WikiAnswers, Stack Exchange), etc. Even though not trained on the training dataset (in an unsupervised manner like TF-IDF, SimCSE, MACLR, RTS), the large mix corpus allows sentence transformers to learn general semantic, covering the in-domain distribution of the datasets.

\section{On the effect of ICT with respect to data type}
\label{app:ablation}

In this section, we first study the difference in performance between CLASP and CLASP+ versions of our algorithm, then the influence of ICT and LACT to training for different types of dataset.

\begin{figure}[h]
    \centering
    \begin{subfigure}[b]{0.48\columnwidth}
        \centering
        \includegraphics[width=\columnwidth]{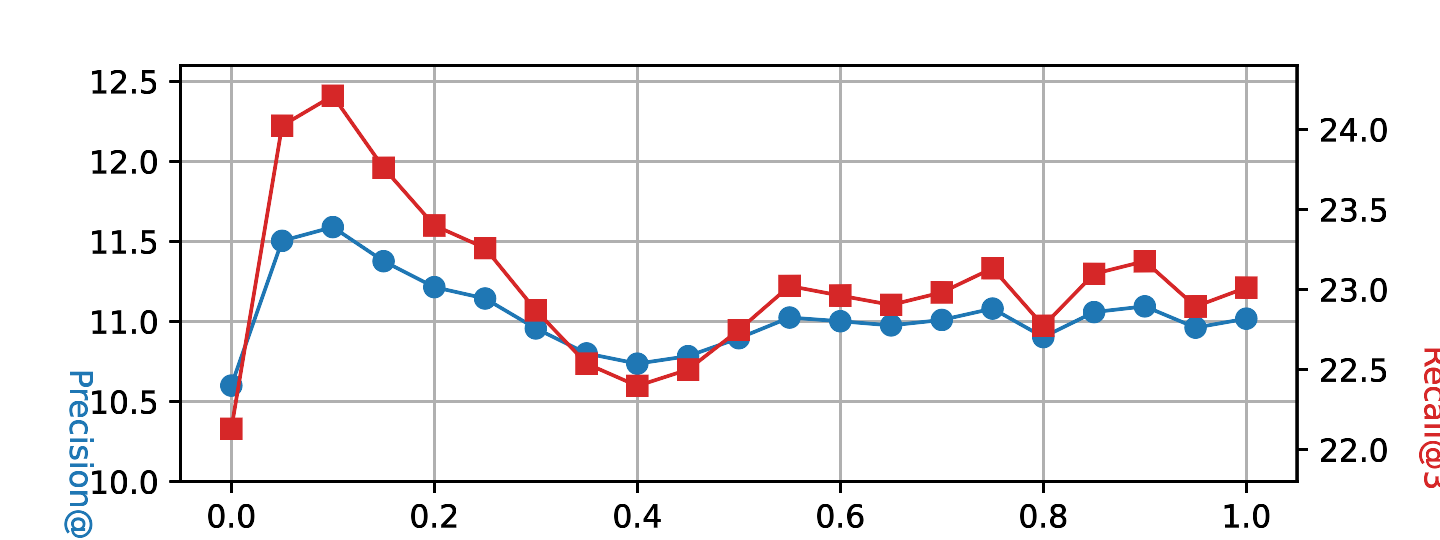}
        \caption{CLASP+}
        \label{fig:sub1}
    \end{subfigure}
    \hfill
    \begin{subfigure}[b]{0.48\columnwidth}
        \centering
        \includegraphics[width=\columnwidth]{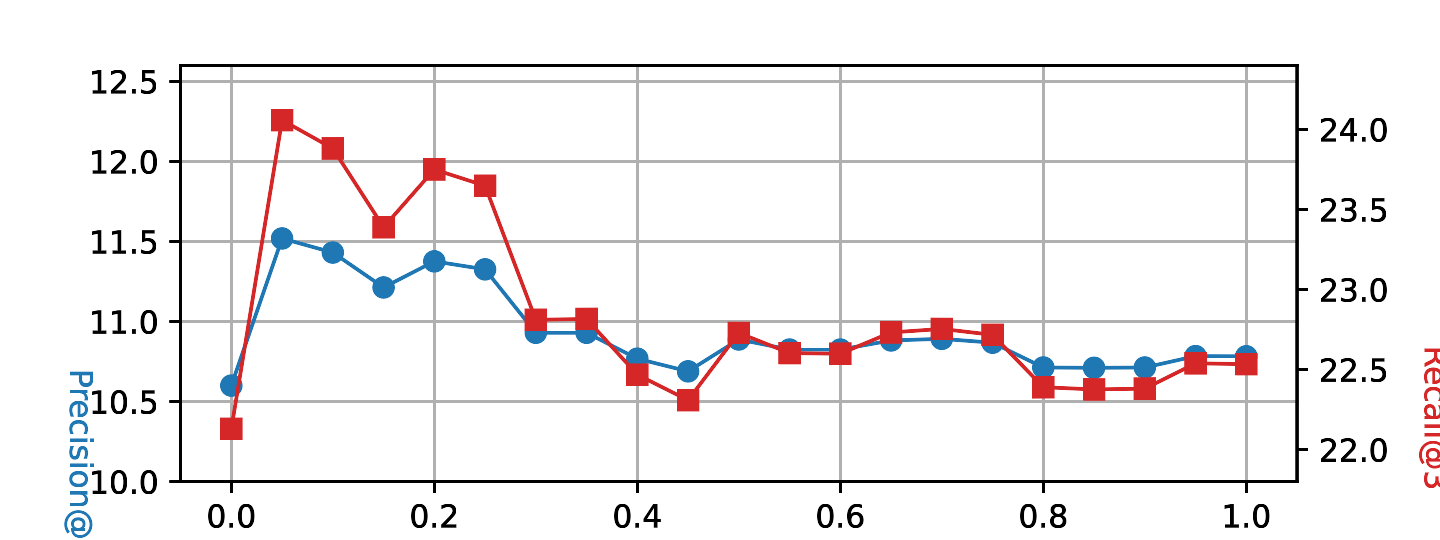}
        \caption{CLASP}
        \label{fig:sub2}
    \end{subfigure}
    \caption{Evolution of P@3 and R@3 with respect to $t/T$, on LF-Amazon-1M}
    \label{fig:zxmtc-evo-1M}
    \begin{subfigure}[b]{0.48\columnwidth}
        \centering
        \includegraphics[width=\columnwidth]{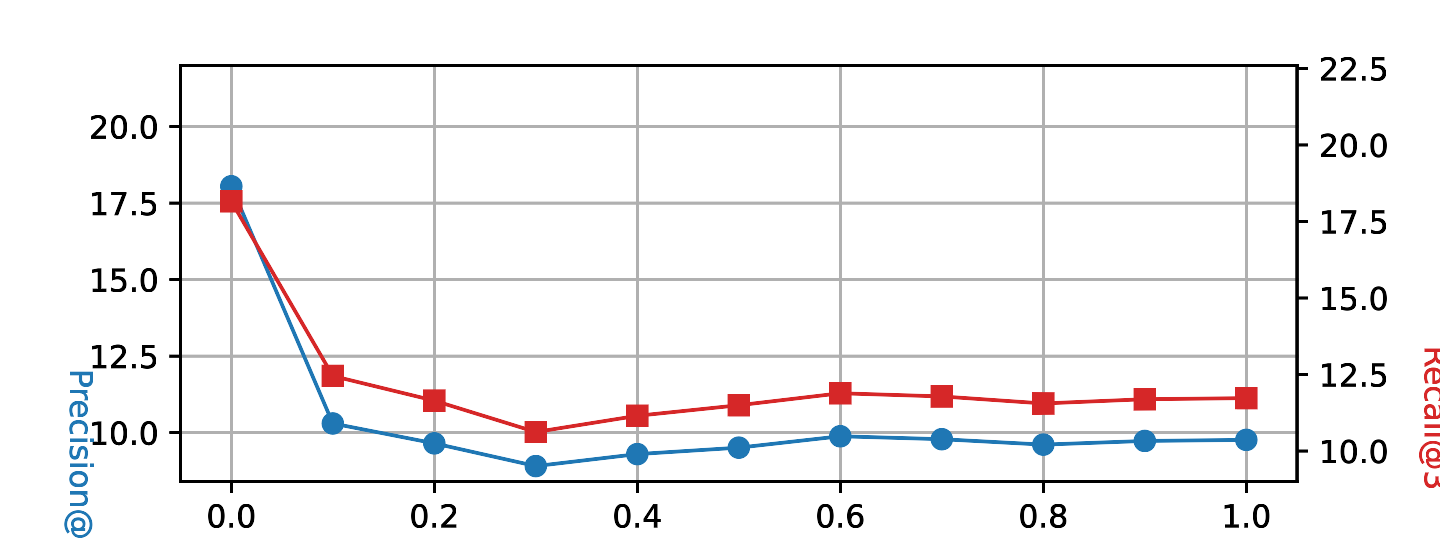}
        \caption{CLASP+}
        \label{fig:sub3}
    \end{subfigure}
    \hfill
    \begin{subfigure}[b]{0.48\columnwidth}
        \centering
        \includegraphics[width=\columnwidth]{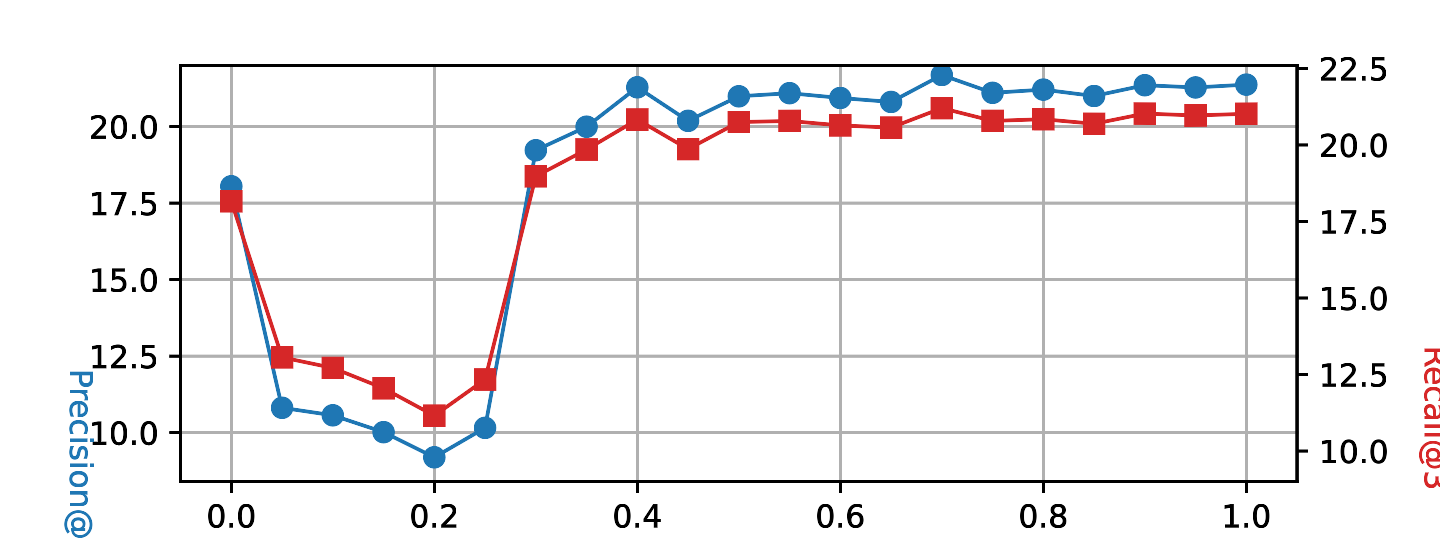}
        \caption{CLASP}
        \label{fig:sub4}
    \end{subfigure}
    \caption{Evolution of P@3 and R@3 with respect to $t/T$, on LF-Wikipedia-500K}
    \label{fig:zxmtc-evo-500K}
\end{figure}

We observe that titles in Amazon datasets often partially resemble the correct labels. For Amazon datasets, document title is similar to one of the correct labels, thus \acrshort{ict} is effective. In \cref{fig:zxmtc-evo-1M}, both CLASP and CLASP+ variants show a performance gain in the \acrshort{ict} in the first $T_1 = 25\%T$ steps. At the end of this stage, the performance drops as the \acrshort{ict} deviates from classification, indicating that \acrshort{ict} may initially enhances in-domain representations but later is not coherent with the classification task.

Meanwhile, titles in Wikipedia datasets are short terms and often repeated in the content texts. As the document body already contains its title, the model tends to rely on lexical cues as a learning shortcut. This trick may harm classification, shown by a remarkable decline in metrics in the first $T_1 = 25\%T$ steps shown in \cref{fig:zxmtc-evo-500K}. Reusing $\mathcal E(0)$ to retrieve pseudo labels actually helps to regain performance from the degraded model $\mathcal E(t=T_1)$ (\cref{fig:sub4}), showing the improvements made by our adversarial proposition. Self-training $\mathcal E(t=T_1)$ from its prediction never recover the initial performance (\cref{fig:sub3}).

Same as observations made in \cref{subsec:zxmtc-ablation}, we notice that the effects of ICT and LACT depends on dataset type. We confirm the previous explanation. Wikipedia datasets contain documents where titles are repeated in the content texts. In this case, \acrshort{ict} objective fallbacks to term overlapping as a learning shortcut. \Acrshort{ict} thus generates noise and becomes harmful to training. At the same time, the effectiveness of \acrshort{lact} is validated, showing the best performance gain.

\end{document}